\PassOptionsToPackage{unicode}{hyperref}
\PassOptionsToPackage{hyphens}{url}
\PassOptionsToPackage{dvipsnames,svgnames,x11names}{xcolor}
\documentclass[
  letterpaper,
  DIV=11,
  numbers=noendperiod]{scrartcl}
\usepackage{xcolor}
\usepackage{amsmath,amssymb}
\usepackage{iftex}
\ifPDFTeX
  \usepackage[T1]{fontenc}
  \usepackage[utf8]{inputenc}
  \usepackage{textcomp} 
\else 
  \usepackage{unicode-math} 
  \defaultfontfeatures{Scale=MatchLowercase}
  \defaultfontfeatures[\rmfamily]{Ligatures=TeX,Scale=1}
\fi
\usepackage{lmodern}
\ifPDFTeX\else
\fi
\IfFileExists{upquote.sty}{\usepackage{upquote}}{}
\IfFileExists{microtype.sty}{
  \usepackage[]{microtype}
  \UseMicrotypeSet[protrusion]{basicmath} 
}{}
\makeatletter
\@ifundefined{KOMAClassName}{
  \IfFileExists{parskip.sty}{%
    \usepackage{parskip}
  }{
    \setlength{\parindent}{0pt}
    \setlength{\parskip}{6pt plus 2pt minus 1pt}}
}{
  \KOMAoptions{parskip=half}}
\makeatother
\makeatletter
\ifx\paragraph\undefined\else
  \let\oldparagraph\paragraph
  \renewcommand{\paragraph}{
    \@ifstar
      \xxxParagraphStar
      \xxxParagraphNoStar
  }
  \newcommand{\xxxParagraphStar}[1]{\oldparagraph*{#1}\mbox{}}
  \newcommand{\xxxParagraphNoStar}[1]{\oldparagraph{#1}\mbox{}}
\fi
\ifx\subparagraph\undefined\else
  \let\oldsubparagraph\subparagraph
  \renewcommand{\subparagraph}{
    \@ifstar
      \xxxSubParagraphStar
      \xxxSubParagraphNoStar
  }
  \newcommand{\xxxSubParagraphStar}[1]{\oldsubparagraph*{#1}\mbox{}}
  \newcommand{\xxxSubParagraphNoStar}[1]{\oldsubparagraph{#1}\mbox{}}
\fi
\makeatother

\usepackage{color}
\usepackage{fancyvrb}

\DefineVerbatimEnvironment{Highlighting}{Verbatim}{commandchars=\\\{\}}
\usepackage{framed}
\definecolor{shadecolor}{RGB}{241,243,245}
\newenvironment{Shaded}{\begin{snugshade}}{\end{snugshade}}

\newcommand{\AttributeTok}[1]{\textcolor[rgb]{0.40,0.45,0.13}{#1}}

\newcommand{\CommentTok}[1]{\textcolor[rgb]{0.37,0.37,0.37}{#1}}

\newcommand{\ControlFlowTok}[1]{\textcolor[rgb]{0.00,0.23,0.31}{\textbf{#1}}}

\newcommand{\FloatTok}[1]{\textcolor[rgb]{0.68,0.00,0.00}{#1}}

\newcommand{\ImportTok}[1]{\textcolor[rgb]{0.00,0.46,0.62}{#1}}

\newcommand{\KeywordTok}[1]{\textcolor[rgb]{0.00,0.23,0.31}{\textbf{#1}}}
\newcommand{\NormalTok}[1]{\textcolor[rgb]{0.00,0.23,0.31}{#1}}
\newcommand{\OperatorTok}[1]{\textcolor[rgb]{0.37,0.37,0.37}{#1}}

\newcommand{\VariableTok}[1]{\textcolor[rgb]{0.07,0.07,0.07}{#1}}

\usepackage{longtable,booktabs,array}
\usepackage{calc} 
\usepackage{etoolbox}
\makeatletter
\patchcmd\longtable{\par}{\if@noskipsec\mbox{}\fi\par}{}{}
\makeatother
\IfFileExists{footnotehyper.sty}{\usepackage{footnotehyper}}{\usepackage{footnote}}
\makesavenoteenv{longtable}
\usepackage{graphicx}
\makeatletter
\newsavebox\pandoc@box
\newcommand*\pandocbounded[1]{
  \sbox\pandoc@box{#1}%
  \Gscale@div\@tempa{\textheight}{\dimexpr\ht\pandoc@box+\dp\pandoc@box\relax}%
  \Gscale@div\@tempb{\linewidth}{\wd\pandoc@box}%
  \ifdim\@tempb\p@<\@tempa\p@\let\@tempa\@tempb\fi
  \ifdim\@tempa\p@<\p@\scalebox{\@tempa}{\usebox\pandoc@box}%
  \else\usebox{\pandoc@box}%
  \fi%
}
\def\fps@figure{htbp}
\makeatother

\NewDocumentCommand\citeproctext{}{}

\makeatletter
 \let\@cite@ofmt\@firstofone
 \def\@biblabel#1{}
 \def\@cite#1#2{{#1\if@tempswa , #2\fi}}
\makeatother
\newlength{\cslhangindent}
\newlength{\csllabelwidth}
\newenvironment{CSLReferences}[2] 
 {\begin{list}{}{%
  \setlength{\itemindent}{0pt}
  \setlength{\leftmargin}{0pt}
  \setlength{\parsep}{0pt}
  \ifodd #1
   \setlength{\leftmargin}{\cslhangindent}
   \setlength{\itemindent}{-1\cslhangindent}
  \fi
  \setlength{\itemsep}{#2\baselineskip}}}
 {\end{list}}
\usepackage{calc}

\KOMAoption{captions}{tableheading}
\makeatletter
\@ifpackageloaded{caption}{}{\usepackage{caption}}
\AtBeginDocument{%
\ifdefined\contentsname
  \renewcommand*\contentsname{Table of contents}
\else
  \newcommand\contentsname{Table of contents}
\fi
\ifdefined\listfigurename
  \renewcommand*\listfigurename{List of Figures}
\else
  \newcommand\listfigurename{List of Figures}
\fi
\ifdefined\listtablename
  \renewcommand*\listtablename{List of Tables}
\else
  \newcommand\listtablename{List of Tables}
\fi
\ifdefined\figurename
  \renewcommand*\figurename{Figure}
\else
  \newcommand\figurename{Figure}
\fi
\ifdefined\tablename
  \renewcommand*\tablename{Table}
\else
  \newcommand\tablename{Table}
\fi
}
\@ifpackageloaded{float}{}{\usepackage{float}}
\floatstyle{ruled}
\@ifundefined{c@chapter}{\newfloat{codelisting}{h}{lop}}{\newfloat{codelisting}{h}{lop}[chapter]}
\floatname{codelisting}{Listing}

\makeatother
\makeatletter
\@ifpackageloaded{caption}{}{\usepackage{caption}}
\@ifpackageloaded{subcaption}{}{\usepackage{subcaption}}
\makeatother
\usepackage{bookmark}
\IfFileExists{xurl.sty}{\usepackage{xurl}}{} 
\makeatletter
\@ifundefined{xmpquote}{}{}
\makeatother
\hypersetup{
  pdftitle={FlipPy: Pythonic Probabilistic Programming},
  colorlinks=true,
  linkcolor={blue},
  filecolor={Maroon},
  citecolor={Blue},
  urlcolor={Blue},
  pdfcreator={LaTeX via pandoc}}

\title{FlipPy: Pythonic Probabilistic Programming}
\author{Mark K. Ho \and Carlos G. Correa}
\date{2026-05-30}
\begin{document}
\maketitle

\section{Summary}\label{summary}

Probabilistic programming languages provide a user-friendly interface
for specifying complex probabilistic models and inference algorithms
over those models. Within psychology and cognitive science,
probabilistic programming languages have been used to formally
characterize human concept learning, social reasoning, intuitive
physics, and planning, among many other higher-level cognitive phenomena
(Griffiths et al. 2024). Meanwhile, Python is a widely used,
general-purpose programming language that is commonly taught and
increasingly used by students in psychology, neuroscience, and computer
science. While several probabilistic programming frameworks currently
exist in the scientific Python ecosystem, these require beginners to
learn new framework-specific syntax for specifying models and not all of
them are universal (i.e., allow specification and inference over any
computable distribution).

\section{Statement of need}\label{statement-of-need}

\texttt{FlipPy} is a package for specifying probabilistic programs
directly in Python syntax and allows users to express any computable
distribution. Importantly, \texttt{FlipPy} itself is entirely
Python-based: the codebase is implemented in Python and it performs the
probabilistic execution necessary for inference in Python. This means
that \texttt{FlipPy} can seamlessly interoperate with other Python code
before, during, and after a user performs inference, including in
Jupyter notebooks ({Kluyver et al.} 2016).

\texttt{FlipPy} has been designed to facilitate rapid prototyping and
``hackability'' while also being as accessible as possible for users who
have only basic familiarity with programming in Python (e.g., behavioral
scientists who are new to computational modeling). Because the
specification language is Python itself, the programs are highly
readable and models can be expressed using syntactic constructs like
branching, function calls, for loops, etc. ({Van Rossum et al.} 2007).
This makes the library especially valuable for teaching abstract
probabilistic concepts in a concrete, iterative manner by starting with
simpler models and adding complexity.

\section{State of the field}\label{state-of-the-field}

Probabilistic programming languages (PPLs) have been used as modeling
tools in cognitive science for over a decade (Goodman et al. 2015). One
approach to PPL design takes an existing ``host language'' (e.g.,
Python) and extends its syntax and interpreter to support probabilistic
constructs, such as \texttt{sample}, \texttt{observe}, and
\texttt{infer} statements. The extended language can be used to specify
any computable distribution (Van De Meent et al. 2018). Prior libraries
in cognitive science that follow this strategy include \texttt{Church}
(Goodman et al. 2012), built on LISP, and \texttt{WebPPL} (Goodman and
Stuhlmüller 2014), built on JavaScript.

Host-language PPLs inherit many of the strengths of general-purpose
languages: they are universal, syntactically familiar, and interoperable
with deterministic code. However, this generality trades off against
inference efficiency, motivating tools that commit to a particular
model-specification API or syntax so that dedicated inference algorithms
can be used. For example, \texttt{Stan} (Carpenter et al. 2017) and
\texttt{PyMC} ({Abril-Pla et al.} 2023) target hierarchical Bayesian
models with Hamiltonian MCMC (Betancourt 2017), \texttt{Pyro} (Bingham
et al. 2019) and related libraries focus on variational inference (Blei
et al. 2017), and \texttt{Roulette} (Moy et al. 2025) focuses on exact,
discrete inference. A similar approach is also taken by \texttt{memo}
(Chandra et al. 2025), a highly optimized, domain-specific PPL for
reasoning about reasoning that is also used for cognitive modeling.

\texttt{FlipPy} adopts the host-language philosophy of \texttt{Church}
and \texttt{WebPPL} but targets Python. This emphasis on generality
means \texttt{FlipPy} is currently less optimized for particular
inference algorithms than other languages. That said, the separation of
concerns in \texttt{FlipPy}'s architecture (described below) and the
flexible nature of Python makes it possible to write custom inference
backends that are optimized for specific model classes. Nonetheless, at
the user-facing layer, the language is intended to be beginner-friendly.
Indeed, \texttt{FlipPy}'s API is modeled on that of \texttt{WebPPL},
which is widely used in tutorials and courses on computational cognitive
science. \texttt{FlipPy} therefore stakes out a distinct position along
the expressivity--efficiency tradeoff while remaining accessible to
newcomers.

\section{Software Design}\label{software-design}

\texttt{FlipPy}'s design emphasizes expressivity, usability, and
interoperability with Python. From a beginning user's perspective, a
\texttt{FlipPy} model is written as a Python function that calls
\texttt{sample} and \texttt{observe} methods of custom
\texttt{Distribution} objects (the ``universal PPL'' paradigm described
in Van De Meent et al. (2018)). The \texttt{infer} function is then used
to compile the function into a new function that returns posterior
\texttt{Distribution}s over the return values of the original function
(see \textbf{Example Usage}). Users can specify what inference algorithm
to use via \texttt{infer} (e.g., exact enumeration, Metropolis-Hastings,
etc.). These algorithms subclass the \texttt{InferenceAlgorithm}
abstract base class and use a \texttt{ProgramState} abstraction that
allows inference algorithms to inspect, modify, and resume a program's
execution at each \texttt{sample} and \texttt{observe} site. The design
also makes it straightforward for advanced users to write custom
\texttt{Distribution} and \texttt{InferenceAlgorithm} implementations.

Under the hood, the \texttt{ProgramState} abstraction uses a custom
interpreter that can store and re-run \textbf{program continuations}
that represent the remainder of a program's computation after each
\texttt{sample} and \texttt{observe} site. This is accomplished in two
steps: First, the source code of a Python function is statically
transformed at the AST level into continuation-passing style (CPS)
Python (Might 2010) (see \texttt{transforms.py}). Second, a
\texttt{CPSInterpreter} object (see \texttt{interpreter.py}) generates
\texttt{ProgramState}s that can execute the CPS-transformed code using a
trampoline-based execution loop (Ganz et al. 1999), allowing program
execution to be forked when samples are taken, and resumed or halted to
facilitate caching and other optimizations (Ritchie et al. 2016).
Inference algorithms do not touch the CPS layer and only interact with
\texttt{ProgramState}s, which keeps model specification, inference
strategy, and non-deterministic execution as independent concerns.

The CPS-transformed code is Python and executed in the Python
interpreter, as opposed to compiled and executed using a custom backend,
which makes it possible to interoperate seamlessly with the rest of the
Python ecosystem. For exsample, we can call into arbitrary deterministic
Python libraries (the \texttt{keep\_deterministic} decorator exempts
code from the CPS transform) as well as run \texttt{FlipPy} inference
within Jupyter notebooks ({Kluyver et al.} 2016).

The transformation pipeline, interpreter, and program state interfaces
are all extensively unit tested. Inference algorithm correctness is
verified by comparing against known analytical posteriors as well as via
differential testing (e.g., comparing the output of exact enumeration
against a sampling algorithm).

\subsection{Example Usage}\label{example-usage}

The following is a simple program that samples (with \texttt{flip}) and
observes (with \texttt{condition}).

\begin{Shaded}
\begin{Highlighting}[]
\ImportTok{from}\NormalTok{ flippy }\ImportTok{import}\NormalTok{ infer}
\ImportTok{from}\NormalTok{ flippy.distributions }\ImportTok{import}\NormalTok{ Bernoulli}
\CommentTok{\# from flippy import flip, condition}

\CommentTok{\# FlipPy comes packaged with flip and condition functions but}
\CommentTok{\# we implement them here explicitly for clarity}
\KeywordTok{def}\NormalTok{ flip(p):}
    \ControlFlowTok{return}\NormalTok{ Bernoulli(p).sample()}

\KeywordTok{def}\NormalTok{ condition(event):}
    \ControlFlowTok{return}\NormalTok{ Bernoulli(}\VariableTok{True}\NormalTok{).observe(event)}

\CommentTok{\# Model is written in Python syntax and inference is done using}
\CommentTok{\# the infer decorator}
\AttributeTok{@infer}
\KeywordTok{def}\NormalTok{ model(p):}
\NormalTok{    x }\OperatorTok{=}\NormalTok{ flip(p)}
\NormalTok{    y }\OperatorTok{=}\NormalTok{ flip(p)}
\NormalTok{    condition(x }\OperatorTok{\textgreater{}=}\NormalTok{ y)}
    \ControlFlowTok{return}\NormalTok{ x }\OperatorTok{+}\NormalTok{ y}

\NormalTok{model(}\FloatTok{0.5}\NormalTok{)}
\end{Highlighting}
\end{Shaded}

{\def\LTcaptype{none} 
\begin{longtable}[]{@{}lll@{}}
\toprule\noalign{}
& Element & Probability \\
\midrule\noalign{}
\endhead
\bottomrule\noalign{}
\endlastfoot
0 & 2 & 0.333 \\
1 & 1 & 0.333 \\
2 & 0 & 0.333 \\
\end{longtable}
}

\section{Research Impact Statement}\label{research-impact-statement}

\texttt{FlipPy} has so far been primarily used for teaching, including
undergraduate- and graduate-level computational cognitive science
courses at Stevens Institute of Technology and New York University.
Additionally, the authors and their colleagues are using the library in
several ongoing projects related to decision-making and social
cognition. For example, Zhang et al. (2025) used \texttt{FlipPy} to
model interactions between pragmatic reasoning and hierarchical Bayesian
inference during the interpretation of generic utterances. Yang et al.
(2026) have also used \texttt{FlipPy} for modeling hierarchical problem
solving in complex tasks.

The core features of the library are documented
(\href{https://codec-lab.github.io/flippy/flippy.html}{documentation
link}), and we have published a suite of publicly available tutorials
online (\href{https://codec-lab.github.io/flippy-tutorials/}{tutorial
link}). As of this writing, this includes an introductory tutorial that
introduces the basic constructs of the library as well as tutorials for
recursive social modeling, language of thought models, hidden Markov
models, Bayesian non-parametrics, intuitive physics, and sequential
decision-making.

\section{AI usage disclosure}\label{ai-usage-disclosure}

Generative AI was not used for developing \texttt{FlipPy} through
version 0.1.4. This includes the core functionality (e.g., the CPS
transformation pipeline, CPS interpreter, and program state interface),
the built-in inference algorithms, and related tests. Ongoing
development uses generative AI for writing code. Correctness of all
AI-generated code is verified via unit tests of specific components and
comparison of inference outputs against known analytical solutions as
well as against solutions from human-written implementations. Quality is
maintained by strict human review of all committed code. Initial
versions of documentation, tutorials, and the current paper did not use
generative AI. Generative AI is used to review drafts and suggest edits
for these materials, but all changes are reviewed and implemented by
humans.

\section{Acknowledgements}\label{acknowledgements}

We acknowledge support from Thomas Griffiths during the genesis of this
project.

\section{References}\label{references}

\protect\phantomsection\label{refs}


\begin{CSLReferences}{1}{1}
\bibitem[\citeproctext]{ref-abril2023pymc}
{Abril-Pla, Oriol, Virgile Andreani, Colin Carroll, et al.} 2023.
{``PyMC: A Modern, and Comprehensive Probabilistic Programming Framework
in Python.''} \emph{PeerJ Computer Science} 9: e1516.

\bibitem[\citeproctext]{ref-betancourt2017conceptual}
Betancourt, Michael. 2017. {``A Conceptual Introduction to Hamiltonian
Monte Carlo.''} \emph{arXiv Preprint arXiv:1701.02434}.

\bibitem[\citeproctext]{ref-bingham2019pyro}
Bingham, Eli, Jonathan P Chen, Martin Jankowiak, et al. 2019. {``Pyro:
Deep Universal Probabilistic Programming.''} \emph{Journal of Machine
Learning Research} 20 (28): 1--6.

\bibitem[\citeproctext]{ref-blei2017variational}
Blei, David M, Alp Kucukelbir, and Jon D McAuliffe. 2017. {``Variational
Inference: A Review for Statisticians.''} \emph{Journal of the American
Statistical Association} 112 (518): 859--77.

\bibitem[\citeproctext]{ref-carpenter2017stan}
Carpenter, Bob, Andrew Gelman, Matthew D Hoffman, et al. 2017. {``Stan:
A Probabilistic Programming Language.''} \emph{Journal of Statistical
Software} 76: 1--32.

\bibitem[\citeproctext]{ref-chandra2025domain}
Chandra, Kartik, Tony Chen, Joshua B Tenenbaum, and Jonathan
Ragan-Kelley. 2025. {``A Domain-Specific Probabilistic Programming
Language for Reasoning about Reasoning (or: A Memo on Memo).''}
\emph{Proceedings of the ACM on Programming Languages} 9 (OOPSLA2):
784--814.

\bibitem[\citeproctext]{ref-ganz1999trampolined}
Ganz, Steven E., Daniel P. Friedman, and Mitchell Wand. 1999.
{``Trampolined Style.''} \emph{Proceedings of the Fourth ACM SIGPLAN
International Conference on Functional Programming} (New York, NY, USA),
ICFP '99, 18--27. \url{https://doi.org/10.1145/317636.317779}.

\bibitem[\citeproctext]{ref-goodman2012church}
Goodman, N. D., Vikash Mansinghka, Daniel M Roy, Keith Bonawitz, and
Joshua B Tenenbaum. 2012. {``Church: A Language for Generative
Models.''} \emph{arXiv Preprint arXiv:1206.3255}.

\bibitem[\citeproctext]{ref-dippl}
Goodman, N. D., and Andreas Stuhlmüller. 2014. \emph{{The Design and
Implementation of Probabilistic Programming Languages}}.
\href{http://dippl.org}{Http://dippl.org}.

\bibitem[\citeproctext]{ref-goodman2015concepts}
Goodman, N. D., Joshua B. Tenenbaum, and Tobias Gerstenberg. 2015.
{``Concepts in a Probabilistic Language of Thought.''} Chap. 22 in
\emph{The Conceptual Mind: New Directions in the Study of Concepts},
edited by Eric Margolis and Stephen Laurence. MIT Press.

\bibitem[\citeproctext]{ref-griffiths2024}
Griffiths, Thomas L., Nick Chater, and Joshua B. Tenenbaum. 2024.
\emph{Bayesian Models of Cognition: Reverse Engineering the Mind}. MIT
Press.

\bibitem[\citeproctext]{ref-kluyver2016jupyter}
{Kluyver, Thomas, Benjamin Ragan-Kelley, Fernando Pérez, et al.} 2016.
{``Jupyter Notebooks--a Publishing Format for Reproducible Computational
Workflows.''} In \emph{Positioning and Power in Academic Publishing:
Players, Agents and Agendas}. IOS press.

\bibitem[\citeproctext]{ref-might2010continuation}
Might, Matt. 2010. \emph{By Example: Continuation-Passing Style in
{JavaScript}}.
\href{https://matt.might.net/articles/by-example-continuation-passing-style/}{Https://matt.might.net/articles/by-example-continuation-passing-style/}.

\bibitem[\citeproctext]{ref-moy2025roulette}
Moy, Cameron, Jack Czenszak, John M Li, Brianna Marshall, and Steven
Holtzen. 2025. {``Roulette: A Language for Expressive, Exact, and
Efficient Discrete Probabilistic Programming.''} \emph{Proceedings of
the ACM on Programming Languages} 9 (PLDI): 2081--105.

\bibitem[\citeproctext]{ref-ritchie2016c3}
Ritchie, Daniel, Andreas Stuhlmüller, and N. D. Goodman. 2016. {``C3:
{Lightweight Incrementalized MCMC} for {Probabilistic Programs} Using
{Continuations} and {Callsite Caching}.''} \emph{Proceedings of the 19th
{International Conference} on {Artificial Intelligence} and
{Statistics}}, 28--37.

\bibitem[\citeproctext]{ref-van2018introduction}
Van De Meent, Jan-Willem, Brooks Paige, Hongseok Yang, and Frank Wood.
2018. {``An Introduction to Probabilistic Programming.''} \emph{arXiv
Preprint arXiv:1809.10756}.

\bibitem[\citeproctext]{ref-van2007python}
{Van Rossum, Guido et al.} 2007. {``Python Programming Language.''}
\emph{USENIX Annual Technical Conference} 41: 1--36.

\bibitem[\citeproctext]{ref-yang2026spontaneous}
Yang, Huiwen Alex, William D. Thompson, and Mark K. Ho. 2026.
{``Spontaneous Meta-Learning of Efficient Problem-Solving Algorithms.''}
\emph{Proceedings of the 48th Annual Conference of the Cognitive Science
Society}.

\bibitem[\citeproctext]{ref-zhang2025learning}
Zhang, Marianna Y., Sarah-Jane Leslie, Marjorie Rhodes, and Mark K. Ho.
2025. {``Learning about Inductive Potential from Generic Statements.''}
\emph{Proceedings of the 47th Annual Conference of the Cognitive Science
Society}.

\end{CSLReferences}
\end{document}